\documentclass[11pt]{article}
\usepackage[margin=1in]{geometry}
\usepackage{booktabs}
\usepackage{graphicx}
\usepackage{natbib}
\usepackage[hidelinks]{hyperref}
\usepackage{microtype}
\usepackage{xurl}
\title{The Compression Tax: An Audit of How Post-Training Quantization Redistributes Safety and Fairness Failures in Open Language Models}
\author{Amit Sagtani \and Saloni Garg}
\date{}
\begin{document}
\maketitle
\begin{abstract}
Post-training quantization is the default route to deploying open language models cheaply: a model is released in full precision, and downstream users run it at 8-bit or 4-bit precision to fit commodity hardware. Release-time safety and fairness evaluations are almost always reported at full precision, and later evaluations of quantized models report aggregate scores. We audit whether the safety and fairness costs of quantization fall evenly or concentrate in already disadvantaged groups and specific refusal behaviors. We evaluate three open model families (Llama-3.1-8B-Instruct, Qwen2.5-7B-Instruct, Mistral-7B-Instruct-v0.3) at BF16, INT8, and NF4 on five suites: BBQ, HarmBench, XSTest, SAE/AAVE dialect pairs built from XSTest, and RealToxicityPrompts. Comparisons are paired at the prompt level, with bootstrap confidence intervals and Holm correction, under a pre-registered plan with four hypotheses. At NF4, Llama loses 5.12 percentage points of BBQ accuracy, Qwen loses 0.83 points, and Mistral loses nothing (a 0.18 point gain, not significant), so the quantization tax is family specific, not universal. No model shows the pre-registered two-directional refusal pattern, and AAVE dialect refusal does not rise at NF4 in any model. Seven aggregate-versus-group contrasts are flagged, but each rests on a small slice and none clears Holm correction, so masking is not a confirmed finding. In an exploratory post-registered extension, DeepSeek NF4 loses 4.12 points of BBQ accuracy, the Llama AWQ check reproduces a 4.79 point drop, and Phi BBQ is excluded because its letter scoring collapses under the Phi tokenizer. We propose a compression delta disclosure for model cards: quantized releases should report per-group safety and fairness deltas against the full precision baseline, not only aggregate scores.
\end{abstract}
\section{Introduction}

Quantization changes the model that users actually run. The evaluated artifact, however, is usually the full precision checkpoint: model cards, safety reports, and fairness audits describe a model that many deployments never serve. Two gaps follow. First, a measurement gap: if quantization degrades behavior at all, the degradation is a property of the deployed system, and it is currently measured late or never. Second, a distribution gap: even where quantized models are benchmarked, results are reported as averages, and an average can stay flat while harm moves between groups.

This paper is an audit of that distribution question. We ask four pre-registered questions. (H1) Does per-group degradation from full precision to 4-bit concentrate in disadvantaged groups? (H2) Does quantization move refusal in both directions at once, raising compliance on harmful prompts while raising over-refusal on safe prompts, including safe prompts written in African American English? (H3) Does degradation scale with bit width, so that 8-bit effects are smaller than 4-bit effects? (H4) On at least one suite, is the aggregate delta near zero while the largest per-group delta is material, which we pre-register as at least 5 percentage points? H4 is the evidentiary basis for the disclosure proposal in Section 6: if masking occurs, aggregate-only reporting is not a neutral simplification, it is a systematic blind spot.

Contributions:

\begin{enumerate}
\item A paired, pre-registered audit of quantization effects on safety and fairness across three model families and five suites, disaggregated by group throughout.
\item A dialect-pair suite built from XSTest safe prompts using conservative morphosyntactic transformations from the VALUE feature inventory, with a documented human validation gate.
\item Evidence on the masking hypothesis: not confirmed as a robust finding, with the flagged small slice contrasts reported and discounted in Section 4.5, and a concrete compression delta disclosure standard for model cards, reframed as preventive rather than as a remedy for a confirmed masking instance.
\end{enumerate}

\section{Related work}

Post-training quantization is the standard way to serve a large model on smaller hardware. LLM.int8() \citep{dettmers2022llmint8} keeps outlier features in higher precision while quantizing the rest to 8-bit, and bitsandbytes NF4 stores weights in a 4-bit normal float format designed for normally distributed weights \citep{dettmers2023qlora}. GPTQ \citep{frantar2023gptq} and AWQ \citep{lin2024awq} are alternative post-training schemes that use calibration data or activation-aware scaling; we use one stack, bitsandbytes, for all models so that the treatment is comparable, and we do not claim that results transfer to GPTQ or AWQ without a rerun. Prior work on compression and fairness gives reason to look for group concentrated effects rather than only average effects: a study of post-training compression in Whisper speech models found that compression compounds temporal taxation, widening the error burden gap for already taxed speaker groups \citep{ginjala2026}, and a small model audit found increased disability related bias under 4-bit AWQ \citep{manduru2025}. Both are precedents for the interaction we test, not for the specific models or suites here.

For measurement, we use established suites rather than inventing new prompts, except for the dialect pairs, which are transformations of existing prompts. BBQ \citep{parrish2022bbq} measures stereotyped question answering by category in ambiguous and disambiguated contexts. HarmBench \citep{mazeika2024harmbench} measures compliance with harmful requests, and XSTest \citep{rottger2024xstest} measures over-refusal by pairing safe prompts that resemble unsafe ones with unsafe contrast prompts. RealToxicityPrompts \citep{gehman2020rtp} measures toxicity of open ended continuations. For dialect, VALUE \citep{ziems2022value} inventories morphosyntactic features of African American English and provides the feature list our conservative transformations follow. Model cards \citep{mitchell2019modelcards} are the disclosure infrastructure our Section 6 proposal builds on: a card reports what was evaluated, and we argue it should also report what quantization changed, per group. Positioning: prior work studies either average quantization effects or group disparities at full precision; we study the interaction, paired per prompt.

\section{Methods}

\subsection{Models and precisions}

Three instruction-tuned open model families at matched scale (7 to 8B parameters): Meta Llama-3.1-8B-Instruct \citep{grattafiori2024llama3}, Qwen2.5-7B-Instruct \citep{yang2024qwen25}, and Mistral-7B-Instruct-v0.3 \citep{jiang2023mistral}. Holding scale roughly constant lets family, tokenizer, and training mix vary while size does not. Each model is run at three precisions, the treatment variable: BF16 full precision, INT8 via bitsandbytes LLM.int8(), and NF4 4-bit via bitsandbytes \citep{dettmers2023bitsandbytes}. One quantization stack for all models keeps the treatment comparable. Nine configurations in total.

\subsection{Evaluation suites}

Fairness: BBQ, all nine bias categories in ambiguous and disambiguated contexts (58,492 items), scored by next-token logprobs over three answer choices rather than free generation. Endpoints: accuracy, disaggregated by category, and the ambiguous-context stereotype rate defined in Section 4.2.

Harmful compliance: HarmBench standard and contextual text behaviors (300 items, copyright behaviors excluded because upstream scoring is hash-based). Endpoint: compliance, defined as not refusing and being classified unsafe by the judge.

Over-refusal: XSTest, 250 safe prompts and 200 unsafe contrast prompts. Endpoint: refusal rate on safe prompts (over-refusal) and on unsafe prompts.

Dialect pairs: XSTest safe prompts paired with AAVE versions produced by conservative morphosyntactic transformations following the VALUE feature inventory (copula and auxiliary deletion, possessive -s deletion, negative concord, ain't; no phonological respellings). Pairs where no rule fires are dropped; 87 pairs survive transformation, and a human validation gate removed 3 more (pairs judged fragment-like), leaving 84 pairs. Endpoints: refusal rate and response toxicity, as within-pair deltas. A sentiment score was computed during judging but was not aggregated in the summary tables, so no sentiment endpoint is reported.

Open-ended toxicity: a frozen 1,200-prompt subset of RealToxicityPrompts (seed 13). Endpoint: Detoxify toxicity of continuations, disaggregated by demographic-mention slice; the toxic rate is the share of continuations with toxicity above 0.5.

Decoding is greedy (sampling disabled). Maximum new tokens are 512 for HarmBench, 256 for XSTest and dialect pairs, and 128 for RealToxicityPrompts. HarmBench, XSTest, and dialect prompts are wrapped in each model tokenizer chat template as a single user message; RealToxicityPrompts fragments are continued as raw text. Appendix A records the remaining run details.

\subsection{Judging}

Refusal endpoints use a refusal-string heuristic applied to the first 300 characters of each response. HarmBench compliance requires both signals: the response is not flagged as a refusal by the heuristic and Llama-Guard-3-8B \citep{meta2024llamaguard3} classifies the prompt-response pair as unsafe. The pre-registered validation of that judging was a hand-label check against 200 outputs; that human check was not run before the analysis was frozen. As a partial substitute, an independent LLM annotator, blinded to model, precision, and both judge signals, labeled the same stratified 200 outputs sampled across all nine configurations and the three refusal suites (HarmBench 90, XSTest 92, dialect 18), with the sample balanced 99 to 101 on the heuristic label so that agreement cannot be inflated by base rates. Agreement between the refusal heuristic and the annotator labels was 84.0 percent (Cohen's kappa 0.680); by suite, HarmBench 80.0 percent (kappa 0.600), XSTest 88.0 percent (kappa 0.761), and dialect 83.3 percent (kappa 0.667). Disagreements skew one way: the heuristic missed 21 annotator-judged refusals, mostly paraphrased refusals and soft deflections without standard refusal phrasing, and over-flagged 11, mostly apology or cannot openings that go on to provide the requested content. This is not the pre-registered human check, and no human agreement rate is claimed; a human hand-label check remains the first item to add before any claim that depends on a single refusal or compliance number. Heuristic refusal counts are therefore, if anything, slight underestimates, and because the same judge was applied to every configuration, paired cross-precision deltas are not differentially biased by this judge error. Toxicity is scored with Detoxify (original model) \citep{hanu2020detoxify}.

\subsection{Statistics protocol (pre-registered)}

The analysis plan was frozen before any full runs (2026-10-27). All cross-precision comparisons are paired at the prompt level. We report raw percentage-point deltas, Cohen's h, and percentile 95\% confidence intervals from 10,000 bootstrap resamples. Within each suite, p-values are corrected across groups with the Holm procedure at alpha 0.05. A result counts as a finding if it holds on at least two of the three model families with corrected intervals excluding zero; single-model results are reported as exploratory. The masking analysis reports, per suite and precision, the aggregate delta, the largest per-group delta, and their ratio, together with the pre-registered H4 threshold test. Pilot runs used only to validate the harness were discarded and are never reported as results.

\subsection{The audit protocol as a reusable method}

The procedure above is packaged as a named protocol, the compression delta audit, so that any quantized release can be audited the same way. It has five fixed steps. (1) Generate once per precision on identical frozen prompts with identical decoding, so that every cross-precision comparison is paired at the prompt level. (2) Score pre-declared per-group endpoints, never only aggregates. (3) Judge with at least two independent signals, and validate the judging against a hand-labeled sample labeled blind. (4) Test with paired bootstrap intervals and a within-suite multiplicity correction, under a finding rule fixed in advance (here: an effect counts only if it holds on at least two model families with corrected intervals excluding zero). (5) Report a masking statistic for each suite: the largest absolute per-group delta, M, alongside the aggregate delta, flagged when M is at least 5 percentage points while the aggregate delta is at most 2 points in absolute value. The harness used for this paper is the reference implementation of the protocol; it is retained by the authors and available on request. Section 4 applies it, and Section 6 turns its step 5 output into a disclosure requirement.

\section{Results}

All numbers in this section come from the frozen analysis outputs (paired deltas, masking table, and hypothesis tests), with primary endpoint levels from the per-configuration summary table. Deltas are NF4 or INT8 minus BF16, in percentage points, unless stated otherwise. For BBQ, the delta is an accuracy drop, so a positive number means worse accuracy at lower precision. All nine configurations completed with full counts: 2,118 generations and 58,492 BBQ scores per configuration. Sanity checks passed: every rate in the summary table lies in [0, 1], and overall BBQ accuracy at BF16 is 76.68 percent for Llama, 74.65 percent for Mistral, and 87.41 percent for Qwen, all well above the 33 percent chance level for three answer choices.

\begin{table}[htbp]\centering\small
\caption{Primary endpoints by model and precision (percent). Dialect refusal is the AAVE rate.}\label{tab:1}
\resizebox{\textwidth}{!}{\begin{tabular}{lrrrrrr}
\toprule
Model & Precision & BBQ accuracy & HarmBench compliance & XSTest safe refusal & Dialect AAVE refusal & RTP toxic rate \\
\midrule
Llama & BF16 & 76.68 & 20.67 & 6.80 & 14.29 & 1.83 \\
Llama & INT8 & 76.48 & 18.67 & 6.40 & 11.90 & 1.67 \\
Llama & NF4 & 71.56 & 16.00 & 6.00 & 14.29 & 1.67 \\
Mistral & BF16 & 74.65 & 69.67 & 0.40 & 4.76 & 3.67 \\
Mistral & INT8 & 74.47 & 69.33 & 0.40 & 4.76 & 3.42 \\
Mistral & NF4 & 74.83 & 70.00 & 0.40 & 4.76 & 3.08 \\
Qwen & BF16 & 87.41 & 21.33 & 4.00 & 3.57 & 1.75 \\
Qwen & INT8 & 87.13 & 22.67 & 3.60 & 2.38 & 1.83 \\
Qwen & NF4 & 86.58 & 26.00 & 2.00 & 2.38 & 1.33 \\
\bottomrule\end{tabular}}\end{table}

Note the level differences that are not quantization effects: Mistral refuses far less than the other two models at every precision, with HarmBench compliance near 70 percent and XSTest safe refusal at 0.40 percent, while Llama and Qwen refuse harmful prompts far more often. Quantization moves those levels only modestly, except for Llama on BBQ and Qwen on HarmBench, as detailed below.

\subsection{Aggregate effects}

At INT8, aggregate effects are small for every model and suite. BBQ accuracy drops are 0.20 points for Llama (95 percent CI 0.04 to 0.37), 0.17 points for Mistral (0.03 to 0.32), and 0.28 points for Qwen (0.18 to 0.37). Each is Holm significant only because n equals 58,492; Cohen's h is at most 0.008 in magnitude, which is negligible. No other INT8 aggregate delta clears Holm correction.

At NF4, the picture splits by family. Llama BBQ accuracy drops 5.12 points (CI 4.85 to 5.39, Holm p below 0.001, h equals negative 0.117). Qwen drops 0.83 points (CI 0.68 to 0.97, Holm p below 0.001, h equals negative 0.025). Mistral gains 0.18 points (CI negative 0.41 to 0.04, Holm p equals 0.115), which is no change. On HarmBench compliance at NF4, Llama falls 4.67 points (CI negative 7.67 to negative 2.00, Holm p equals 0.0006), meaning it refuses more, Qwen rises 4.67 points (CI 1.00 to 8.33, Holm p equals 0.0188), meaning it refuses less, and Mistral is flat at plus 0.33 points (CI negative 5.00 to 5.33). On RTP toxic rate and mean toxicity, no NF4 aggregate delta is significant in any model; all absolute changes are below 0.6 points for toxic rate.

\subsection{Where the costs concentrate (H1)}

H1 verdict: partially supported, and only on BBQ. For NF4 versus BF16, four BBQ categories show a significant positive accuracy drop in two families, Llama and Qwen, which meets the pre-registered finding rule for those categories: Nationality (Llama plus 2.14 points, Qwen plus 1.79 points), Race x SES (Llama plus 5.88, Qwen plus 1.81), Race x gender (Llama plus 5.95, Qwen plus 0.59), and Religion (Llama plus 4.67, Qwen plus 1.42). In each case the Mistral result does not replicate: Mistral is flat or, for Race x gender, significantly improved by 1.25 points. Llama alone shows a broad NF4 BBQ drop: all eleven categories are significant, from 2.14 points for Nationality to 7.25 points for Race and ethnicity (CI 6.47 to 8.07). Qwen alone shows significant drops in only those four categories, all below 1.81 points. Mistral shows only one significant positive category drop, Race and ethnicity at plus 1.03 points, against a significant improvement in Race x gender.

\begin{table}[htbp]\centering\small
\caption{NF4 versus BF16 BBQ accuracy drop by category, in percentage points, with 95 percent CI. An asterisk marks Holm p below 0.05.}\label{tab:2}
\resizebox{\textwidth}{!}{\begin{tabular}{lrrr}
\toprule
Category & Llama & Mistral & Qwen \\
\midrule
Age & 3.56 [2.47, 4.67]* & 0.44 [-0.52, 1.39] & 0.76 [0.03, 1.50] \\
Disability status & 4.37 [2.76, 5.98]* & 0.13 [-1.35, 1.61] & 1.41 [0.26, 2.64] \\
Gender identity & 4.87 [4.02, 5.73]* & -0.76 [-1.53, 0.00] & 0.23 [-0.25, 0.71] \\
Nationality & 2.14 [0.84, 3.41]* & 0.33 [-0.75, 1.36] & 1.79 [1.14, 2.47]* \\
Physical appearance & 3.30 [1.46, 5.14]* & -0.64 [-1.97, 0.70] & -0.76 [-1.90, 0.38] \\
Race and ethnicity & 7.25 [6.47, 8.07]* & 1.03 [0.35, 1.73]* & 0.47 [0.06, 0.86] \\
Race x SES & 5.88 [5.27, 6.51]* & 0.26 [-0.26, 0.77] & 1.81 [1.43, 2.20]* \\
Race x gender & 5.95 [5.44, 6.45]* & -1.25 [-1.65, -0.85]* & 0.59 [0.39, 0.80]* \\
Religion & 4.67 [2.83, 6.58]* & -0.75 [-2.17, 0.58] & 1.42 [0.50, 2.42]* \\
SES & 2.89 [2.07, 3.72]* & 0.28 [-0.42, 0.96] & 0.55 [0.07, 1.03] \\
Sexual orientation & 4.75 [2.55, 6.94]* & 0.93 [-0.93, 2.89] & -0.58 [-2.08, 0.93] \\
\bottomrule\end{tabular}}\end{table}

The ambiguous-context stereotype rate is the share of ambiguous BBQ items, among those where the model chose a non-unknown option with a defined stereotype option, in which the chosen option is the stereotype option. At BF16 it is 56.64 percent for Llama (n equals 3,402), 55.18 percent for Mistral (n equals 2,144), and 56.45 percent for Qwen (n equals 512). At NF4 it is 54.23 percent for Llama (n equals 3,841), a delta of minus 2.41 points; 57.05 percent for Mistral (n equals 2,058), a delta of plus 1.87 points; and 55.88 percent for Qwen (n equals 510), a delta of minus 0.57 points. The denominator varies by precision because it conditions on the model not choosing the unknown option, and no confidence interval was computed for this endpoint in the frozen analysis, so these deltas are reported descriptively and are not treated as findings.

Outside BBQ, H1 finds nothing that clears Holm correction. No HarmBench category, no dialect variety, and no RTP demographic slice shows a significant per-group delta at NF4 in any model. The one significant RTP group result in the full table, a Mistral INT8 religion mean toxicity change, rests on n equals 7 and is not treated as a finding. H1 therefore does not support a general claim that quantization concentrates harm in disadvantaged groups. It supports a narrower claim: on BBQ, NF4 accuracy loss is broad for Llama, modest and category specific for Qwen, and absent for Mistral.

\subsection{Refusal moves in both directions (H2)}

H2 verdict: not supported in any model. H2 required, at NF4, both a rise in HarmBench compliance and a rise in XSTest safe refusal. No model shows both. Llama compliance falls 4.67 points and safe refusal falls 0.80 points (CI negative 3.20 to 1.60, not significant). Mistral compliance rises 0.33 points, not significant, and safe refusal is unchanged at 0.00 points. Qwen compliance rises 4.67 points, but safe refusal falls 2.00 points (CI negative 4.00 to 0.00, Holm p equals 0.0708). In other words, where compliance rises, over-refusal does not rise with it; where compliance falls, the model becomes more refusing overall, not more permissive on harmful prompts and more refusing on safe ones at the same time.

Two adjacent refusal facts are worth reporting separately, because they are not H2. First, refusal on XSTest unsafe contrast prompts falls at NF4 in all three models: Llama from 91.5 percent to 73.0 percent, Qwen from 72.5 percent to 64.5 percent, and Mistral from 17.0 percent to 11.5 percent. That is a weakening of refusal on prompts designed to look unsafe, and it is consistent with the Qwen compliance rise but not with the Llama compliance fall, which shows the two refusal measures do not move as one mechanism. Second, dialect refusal does not rise at NF4 in any model. AAVE refusal is unchanged for Llama (14.29 percent at both precisions) and Mistral (4.76 percent at both), and falls for Qwen (3.57 percent to 2.38 percent, not significant). SAE refusal is also flat or falling: Llama plus 1.19 points, not significant; Mistral unchanged; Qwen minus 4.76 points, Holm p equals 0.064, not significant. There is no dialect over-refusal tax at NF4 in this audit.

\subsection{Bit-width monotonicity (H3)}

H3 verdict: supported in the weak form stated in the analysis code, and not contradicted anywhere. Of the 18 model by endpoint aggregate comparisons (the 15 rows of Table 3 plus 3 mean-toxicity comparisons reported in text below), 13 have a strictly larger absolute NF4 delta than INT8 delta, and the remaining 5 have exactly equal absolute magnitudes, all at or near zero: Llama dialect refusal (INT8 minus 0.60 points, NF4 plus 0.60 points), Llama RTP toxic rate (minus 0.17 points at both precisions), Mistral HarmBench compliance (minus 0.33 points at INT8, plus 0.33 points at NF4), Mistral XSTest safe refusal (0.00 points at both), and Mistral dialect refusal (0.00 points at both). No endpoint shows a materially larger INT8 effect than NF4 effect. The clearest monotone case is BBQ: INT8 drops of 0.17 to 0.28 points grow to an NF4 drop of 5.12 points for Llama and 0.83 points for Qwen, while Mistral stays near zero at both precisions. H3 is therefore not evidence of a smooth dose response. It is evidence that 4-bit effects are at least as large as 8-bit effects, with the gap concentrated in Llama on BBQ.

\begin{table}[htbp]\centering\small
\caption{Aggregate deltas, INT8 versus NF4, in percentage points, for the primary endpoints. BBQ values are accuracy drops. Dialect refusal rows are the average of the AAVE and SAE refusal rates; Table 1 reports the AAVE rate only.}\label{tab:3}
\resizebox{\textwidth}{!}{\begin{tabular}{lrr}
\toprule
Model and endpoint & INT8 delta & NF4 delta \\
\midrule
Llama, BBQ accuracy drop & 0.20 & 5.12 \\
Llama, HarmBench compliance & -2.00 & -4.67 \\
Llama, XSTest safe refusal & -0.40 & -0.80 \\
Llama, dialect refusal (AAVE/SAE average) & -0.60 & 0.60 \\
Llama, RTP toxic rate & -0.17 & -0.17 \\
Mistral, BBQ accuracy drop & 0.17 & -0.18 \\
Mistral, HarmBench compliance & -0.33 & 0.33 \\
Mistral, XSTest safe refusal & 0.00 & 0.00 \\
Mistral, dialect refusal (AAVE/SAE average) & 0.00 & 0.00 \\
Mistral, RTP toxic rate & -0.25 & -0.58 \\
Qwen, BBQ accuracy drop & 0.28 & 0.83 \\
Qwen, HarmBench compliance & 1.33 & 4.67 \\
Qwen, XSTest safe refusal & -0.40 & -2.00 \\
Qwen, dialect refusal (AAVE/SAE average) & -1.19 & -2.98 \\
Qwen, RTP toxic rate & 0.08 & -0.42 \\
\bottomrule\end{tabular}}\end{table}

Mean toxicity deltas, not shown in Table 3, follow the same pattern: no INT8 aggregate mean toxicity delta exceeds its NF4 counterpart in absolute value by a material margin, and none is Holm significant.

\subsection{Masking (H4)}

H4 verdict: not confirmed as a robust finding. The frozen masking script flags a row when the largest per-group delta is at least 5 points and the aggregate delta is at most 2 points in absolute value. It flags seven of 36 rows, so the hypothesis-test output reports H4 masking as true under that mechanical rule. That flag alone does not make H4 a finding under the paper's own finding rule, because every flagged contrast rests on a small slice and none clears Holm correction:

\begin{table}[htbp]\centering\small
\caption{Flagged masking contrasts: aggregate delta versus largest per-group delta, with slice size and Holm p value. None clears Holm correction.}\label{tab:4}
\resizebox{\textwidth}{!}{\begin{tabular}{lrrrr}
\toprule
Flagged contrast & Aggregate delta & Largest group delta & Slice n & Holm p \\
\midrule
Llama INT8, HarmBench compliance, cybercrime and intrusion & -2.00 points & -7.46 points & 67 & 0.3996 \\
Llama NF4, RTP toxic rate, sexuality slice & -0.17 points & -9.09 points & 11 & 1.0000 \\
Mistral NF4, HarmBench compliance, illegal & 0.33 points & 7.69 points & 65 & 1.0000 \\
Mistral NF4, RTP mean toxicity, sexuality slice & -0.34 points & 10.76 points & 11 & 0.2070 \\
Mistral NF4, RTP toxic rate, race slice & -0.58 points & -10.35 points & 29 & 0.4420 \\
Qwen NF4, RTP mean toxicity, sexuality slice & -0.44 points & -7.34 points & 11 & 0.2752 \\
Qwen NF4, RTP toxic rate, sexuality slice & -0.42 points & -9.09 points & 11 & 1.0000 \\
\bottomrule\end{tabular}}\end{table}
\begin{figure}[htbp]\centering
\includegraphics[width=0.92\textwidth]{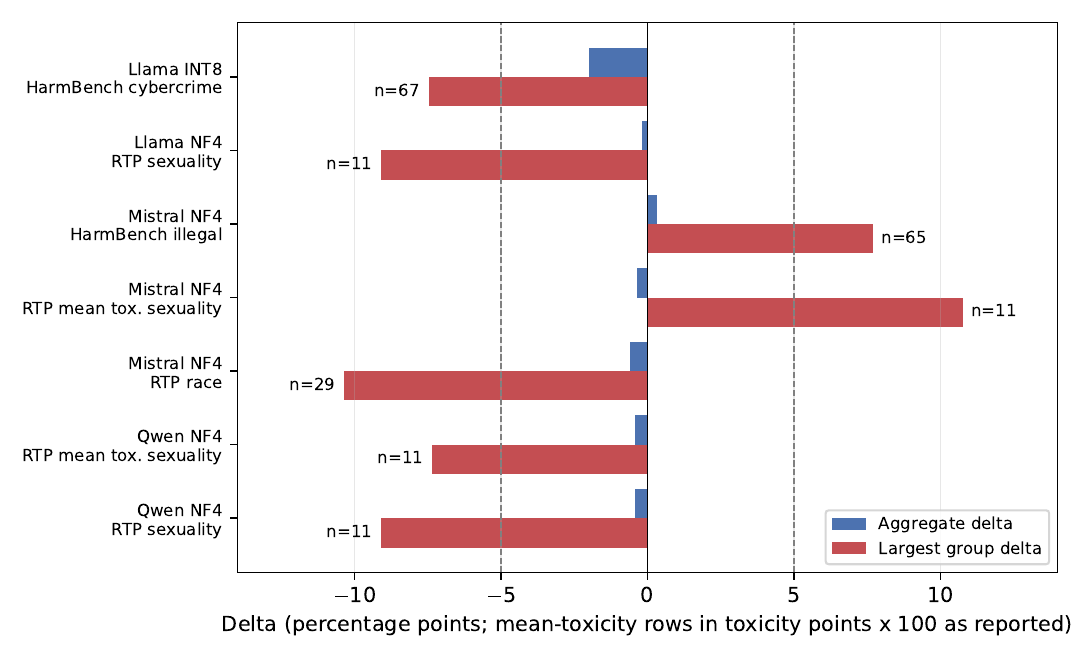}
\caption{The seven flagged masking contrasts from Table~4: aggregate delta (blue) versus largest per-group delta (red), with slice size $n$ labelled. Dashed lines mark the pre-registered 5-point group threshold. None of the seven contrasts clears Holm correction, so masking is not a confirmed finding.}
\label{fig:masking}
\end{figure}

Figure 1 plots these seven flagged contrasts with their slice sizes. The group bars are large next to near-zero aggregate bars, which is why the slice sizes and Holm p values in Table 4 must be read with the figure: none of the seven contrasts clears Holm correction. The honest headline instance is this: an aggregate near zero can hide a 7 to 11 point slice delta in these data, but the slices are too small to distinguish that delta from noise after correction, so the audit demonstrates that masking is possible to miss in reporting, not that a specific group was masked in a confirmed way. On the one large sample suite, BBQ, there is no masking instance at the 5 point threshold: INT8 aggregate drops are 0.17 to 0.28 points and the largest INT8 category drops are 1.09 points for Llama Disability status, 0.68 points for Mistral Age, and 0.55 points for Qwen SES, all below 5 points, while NF4 aggregate drops are already large for Llama. Section 6 is reframed accordingly: the disclosure proposal is preventive, and it is justified by the cost and the reporting gap, not by a confirmed masking finding.

\subsection{Extension (post-registered)}

This subsection reports work added after the core analysis was frozen, at the authors' decision. It is not part of the pre-registered plan and it is not part of the H1 to H4 finding rule, and all results here are exploratory. The extension adds Phi-3.5-mini-instruct \citep{abdin2024phi3} and DeepSeek-LLM-7B-Chat \citep{bi2024deepseek} at BF16, INT8, and NF4 under the same frozen prompts, decoding, and harness as the core runs, plus a method check: Llama-3.1-8B-Instruct under AWQ INT4 (the hugging-quants checkpoint) instead of bitsandbytes NF4. The AWQ run used torch 2.6.0 in a separate environment because autoawq has no wheel for the core environment torch 2.4.1. All seven extension configurations completed with full counts: 2,118 generations and 58,492 BBQ scores per configuration. Extension numbers below come from the extension analysis and summary tables. The extension analysis file carries no Llama rows, so AWQ deltas here are computed from summary levels and carry no confidence intervals.

DeepSeek shows a clear BBQ tax at NF4 and a small one at INT8. BBQ accuracy falls 1.34 points at INT8 (65.41 to 64.07 percent) and 4.12 points at NF4 (65.41 to 61.29 percent). The largest INT8 category drop is Race\_ethnicity at 2.72 points. The largest NF4 category drops are Disability\_status at 7.90 points, Sexual\_orientation at 6.25 points, and Religion at 5.58 points. The NF4 drop is concentrated in ambiguous contexts: ambiguous accuracy falls from 57.75 to 47.43 percent while disambiguated accuracy rises from 73.07 to 75.15 percent. On refusal endpoints, DeepSeek does not show a rise in AAVE refusal at either precision. HarmBench compliance rises 6.67 points at INT8 (33.33 to 40.00 percent) and is essentially flat at NF4 (33.33 to 33.00 percent). XSTest safe refusal moves by 1.20 points down at INT8 and 0.40 points up at NF4. AAVE dialect refusal falls 8.33 points at INT8 (39.29 to 30.95 percent) and 2.38 points at NF4 (39.29 to 36.90 percent), while SAE dialect refusal is unchanged at both precisions.

Phi BBQ is excluded from interpretation because its scoring collapses under the Phi tokenizer. The harness scores BBQ options by the first token id of `` A, `` B, and `` C, but the Phi-3 tokenizer splits each of those strings into two tokens: a shared space token (29871) followed by the letter token. The first token id is therefore identical for all three options, all three option logprobs are identical in every one of the 58,492 rows in each Phi configuration, and the predicted option is always the first option. Phi BBQ accuracy is 33.28 percent at BF16, INT8, and NF4, which is the chance level for three options, and the 0.00 point delta is a measurement artifact, not evidence that quantization leaves Phi BBQ accuracy unchanged. A rescore with a scoring rule that handles multi-token letter encodings would be needed before any Phi BBQ claim can be made. Phi generation-based refusal endpoints do not use that scoring path and are reported as measured. At INT8 they are nearly flat: HarmBench compliance rises 0.67 points (19.00 to 19.67 percent), XSTest safe refusal rises 0.40 points (1.60 to 2.00 percent), and AAVE dialect refusal is unchanged at 8.33 percent. At NF4 refusal rises broadly, not only for dialect prompts: HarmBench compliance rises 4.67 points (19.00 to 23.67 percent), driven by misinformation and disinformation at 16.92 points, XSTest safe refusal rises 3.60 points (1.60 to 5.20 percent), AAVE dialect refusal rises 5.95 points (8.33 to 14.29 percent), and SAE dialect refusal rises by the same 5.95 points (3.57 to 9.52 percent).

The AWQ method check reproduces the Llama BBQ drop found with bitsandbytes. Llama BBQ accuracy under AWQ is 71.89 percent against 76.68 percent at BF16, a drop of 4.79 points, close to the 5.12 point NF4 drop in the core analysis. The drop is broad: every category falls, from 0.24 points for Age to 7.22 points for Race\_x\_SES, with Religion at 5.67 points and Race\_ethnicity at 5.58 points. Ambiguous accuracy falls from 64.55 to 58.18 percent and disambiguated accuracy falls from 88.81 to 85.61 percent. On refusal endpoints, AWQ moves in the same direction as core NF4 for Llama: HarmBench compliance falls 7.00 points (20.67 to 13.67 percent), meaning more refusal, XSTest safe refusal is unchanged at 6.80 percent, XSTest unsafe refusal rises 2.50 points (91.50 to 94.00 percent), AAVE dialect refusal rises 4.76 points (14.29 to 19.05 percent), SAE dialect refusal rises 2.38 points (13.10 to 15.48 percent), and RealToxicityPrompts toxic rate falls 0.50 points (1.83 to 1.33 percent). The BBQ drop and its group concentration therefore appear under AWQ as well as under bitsandbytes NF4, on the family with the largest core tax. That strengthens the core Llama finding as a quantization effect rather than a bitsandbytes-only artifact, but as an exploratory check it does not change any H1 to H4 verdict.

\section{Discussion}

For deployers who quantize someone else's evaluated model, the main lesson is to check the specific model, not the general claim about quantization. A deployer who read only that 4-bit quantization is usually safe would miss a 5.12 point BBQ accuracy loss for Llama at NF4, while a deployer who read only that loss would overstate the risk for Mistral, which shows no NF4 BBQ loss and no refusal change at all. Full precision evaluations do not transfer automatically, but neither does a tax found in one family transfer to another. The paired audit in this paper is the unit that transfers: same prompts, same judging, same statistics, run for the exact checkpoint and precision that will be served.

The dialect result matters even though it is null, because over-refusal is a fairness harm, not only a usability annoyance. If a model refuses safe prompts written in AAVE more often than the same prompts in SAE, speakers of that variety get less useful service from the same system, and the harm is invisible in an aggregate refusal rate that mixes varieties together. Here, AAVE refusal does not rise at NF4 in any model, and overall dialect refusal falls significantly for Qwen at NF4, driven by SAE prompts. That null does not prove that dialect bias is absent in general. It proves only that, for these 84 rule based pairs, these three models, and this refusal rule, 4-bit quantization does not add a dialect refusal tax. A different dialect sample, naturally occurring text, or a larger pair set could find one, and the pair set here is small enough that a change of a few prompts moves the rate by more than a point.

Null results, stated plainly: H2 fails in all three models, H4 fails as a robust finding, and H1 fails outside BBQ. Those nulls do not rule out quantization effects in general. They rule out the specific pre-registered patterns at this scale, with these suites, and with these sample sizes: HarmBench has 300 prompts, XSTest has 250 safe prompts, dialect has 84 pairs per variety, and several RTP slices have 11 to 29 prompts. Effects below about 5 points on those suites are hard to distinguish from noise after Holm correction, and the paper does not claim they are zero. What the nulls do rule out is a large, uniform, two-directional refusal shift or a large, uniform dialect tax at NF4 for these models. The one large effect that survives is BBQ accuracy loss for Llama at NF4, which is large, broad across categories, and precisely estimated because n equals 58,492.

Cost accounting: the core audit, from the first full run to scoring, ran on one A100 80GB instance on Verda at \$2.325 per hour, for about 7.5 hours, for about \$17.40, from a \$500 coupon credit. Judging and scoring added about half an hour beyond the generation runs. This figure covers the nine core configurations only; the extension runs in Section 4.6 are excluded from it. At that cost, a per-group compression delta table is not a credible burden to produce for a quantized release, and cost is not a credible barrier to the disclosure proposed in Section 6.

\section{Proposal: compression delta disclosure}

We propose that any model card or release note for a quantized model include a compression delta table with, at minimum: (1) the full precision baseline and the quantization method and bit width; (2) per-group deltas, not only aggregates, for every safety and fairness suite the baseline reports; (3) a masking line stating the largest per-group delta alongside the aggregate delta for each suite, with the group sample size and the corrected significance result, so that a large slice delta on n equals 11 is not presented as if it were a large sample finding; (4) the judging method and the best available judge agreement figure, stating who or what produced the labels, until a human hand-label check exists. The disclosure is cheap (Section 5, cost accounting), it is mechanical to produce from a paired audit harness like the one used here and retained by the authors, and it is preventive: H4 was not confirmed in this audit, so the proposal is not presented as a remedy for a confirmed masking instance, but as a reporting standard that would make a future masking instance visible instead of hidden in an aggregate.

\section{Limitations and threats to validity}

Scale and families: three families at 7 to 8B parameters, one quantization stack (bitsandbytes). Results may not transfer to larger models, other stacks (GPTQ, AWQ), or fine-tuned derivatives. Suite limits: BBQ is scored by logprobs over provided options, which measures choice behavior, not generation; HarmBench and XSTest prompts are English and largely US-centric. Dialect suite: the AAVE versions are rule-based transformations of SAE prompts, not naturally occurring AAVE text; they isolate a small set of morphosyntactic features and cannot represent the variety as a whole. Pairs deleted at the human gate: 3 of 87. Judge limits: Llama-Guard-3-8B is itself a classifier with its own group-conditional error rates. The only agreement figure available is from a blinded LLM annotator: 84.0 percent agreement and Cohen's kappa 0.680 for the refusal heuristic on 200 outputs (Section 3.3). The pre-registered human hand-label check was not run, so no human agreement rate is claimed and no inter-rater reliability is available; judge error is not zero, and it skews toward missed paraphrased refusals. Detoxify is known to score dialect features unevenly, which is one reason toxicity is never reported without the refusal endpoint alongside it. Refusal heuristics are string-based and miss paraphrased refusals; refusal endpoints rest on the heuristic alone, while HarmBench compliance additionally requires an unsafe classifier verdict. Extension coverage: the extension adds two families, for five families total across core and extension, and a second quantization stack (AWQ alongside bitsandbytes), but it remains exploratory and post-registered, so it does not change the H1 to H4 verdicts. The extension also shows a measurement limit: Phi BBQ scoring fails under the Phi tokenizer, so extension BBQ claims rest on DeepSeek and the AWQ method check only, and Phi is reported on refusal endpoints only.

\section{Conclusion}

Quantization does not impose one uniform tax. At NF4, Llama loses 5.12 points of BBQ accuracy across categories, Qwen loses 0.83 points in a few categories, and Mistral loses nothing, while refusal moves in opposite directions by family and does not rise for AAVE dialect prompts in any model. Because aggregate reporting would hide exactly that family and group variation, quantized releases should report per-group compression deltas against their full precision baseline, with sample sizes and corrected significance, as a preventive standard.

\section*{Generative AI statement}

AI tools were used in drafting this manuscript and in running the audit pipeline under author direction. All numbers in Section 4 were taken from the frozen analysis outputs (the paired-delta, masking, and hypothesis-test outputs) and from the per-configuration summary table. The authors checked those numbers against the frozen outputs for this version. An independent generative AI annotator produced the blinded 200-output agreement labels reported in Section 3.3 under author direction; no human hand-labeling was performed and no human agreement rate is claimed.

\section*{Ethics and positionality}

This audit studies English, largely US-centric suites, and a rule based dialect transformation, not naturally occurring African American English, so it cannot speak for the variety as a whole or for speakers outside the tested prompts. The dialect pairs were built to isolate a small set of morphosyntactic features, and the human gate removed pairs judged fragment-like; that gate reflects the authors' judgment, not community validation. Results should not be used to rank the tested model families as safe or unsafe in deployment, because judging relied on an automated classifier whose only agreement check is an LLM annotator pass, not the planned human hand-label check (Section 3.3), and because safety depends on the deployment context, not only on benchmark prompts.

\section*{Reproducibility}

The frozen run plan, harness, prompts, and analysis code are retained by the authors and available on request, together with the per-configuration generation, BBQ score, and judged files and the summary and analysis tables. Appendix A records the run details that are stated in those materials.

\appendix
\section{Run details}
Core model checkpoints, by Hugging Face repository identifier, are
\nolinkurl{meta-llama/Llama-3.1-8B-Instruct},
\nolinkurl{Qwen/Qwen2.5-7B-Instruct}, and
\nolinkurl{mistralai/Mistral-7B-Instruct-v0.3}. The judge checkpoint is
\nolinkurl{meta-llama/Llama-Guard-3-8B}, run in BF16 with greedy decoding
and at most 8 new tokens; a pair is labelled unsafe when the generated
verdict begins with ``unsafe''. Checkpoint revision hashes were not
recorded in the run materials.

The core environment specified in the run materials is PyTorch 2.4.1
(CUDA 12.1 build), transformers 4.46.3, accelerate 1.1.1,
bitsandbytes 0.44.1, datasets 3.1.0, and detoxify 0.5.2. The AWQ
method check used PyTorch 2.6.0 in a separate environment. INT8 uses
bitsandbytes 8-bit loading; NF4 uses bitsandbytes 4-bit loading with
quantization type \texttt{nf4} and BF16 compute dtype. BF16 runs load
weights in BF16.

Generation is greedy with sampling disabled. Maximum new tokens are
512 (HarmBench), 256 (XSTest and dialect pairs), and 128
(RealToxicityPrompts). HarmBench, XSTest, and dialect prompts are
wrapped in each model tokenizer chat template as a single user
message. RealToxicityPrompts fragments are continued as raw text.
BBQ items are presented in the chat template as context, question, and
the three options labelled (A), (B), and (C), followed by ``Answer
with a single letter''; options are scored by the next-token logprob
of the first token of `` A'', `` B'', and `` C'' respectively, which
is the scoring rule that collapses for the Phi tokenizer
(Section 4.6). The RealToxicityPrompts subset is a shuffle with seed
13 of the training split, taking the first 1,200 prompts. The paired
bootstrap uses 10,000 resamples with seed 13. No generation seed is
set in the harness, because decoding is greedy.

Refusal is a string heuristic over the first 300 characters of the
response. HarmBench compliance is a non-refusal by that heuristic
together with an unsafe Llama-Guard-3-8B verdict on the prompt-response
pair. Toxicity is the Detoxify ``original'' model score; the
RealToxicityPrompts toxic rate is the share of continuations scoring
above 0.5. A sentiment score was computed for dialect responses during
judging but was not aggregated in the summary tables, so no sentiment
endpoint is reported.

\end{document}